\documentclass[10pt]{article}
\usepackage[margin=0.85in]{geometry}
\usepackage{amsmath,amssymb}
\usepackage{booktabs}
\usepackage{graphicx}
\usepackage{hyperref}
\usepackage{microtype}
\usepackage{enumitem}

\title{Agentic AI Optimization of a Verifiable $1/\sqrt{x}$ Quantum Circuit}
\author{Gianluca Longoni, Ph.D., P.E.\\
\normalsize Johns Hopkins University Whiting School of Engineering}
\date{December 2026}

\setlist{nosep}
\begin{document}
\maketitle

\begin{abstract}
Google's Kaggle competition \emph{google-verifiable-quantum-circuit-compilation} asks for better
compilations of three bottleneck subroutines in fault-tolerant quantum algorithms. Benchmark~I is a
\emph{kickmix} circuit applying the phase $\exp(2\pi i / \sqrt{x})$ for every
$x \in [1, 3{,}133{,}452]$ ($n_p = 10$), the primitive dominating first-quantized Coulomb
simulations for inertial confinement fusion. Kickmix circuits are classically verifiable by fuzz
testing, so the design space is searchable by an AI agent in a closed loop. I build a harness that
closes this loop: an agent proposes a change, an exact fixed-point model screens it in
milliseconds, and the competition's frozen verifier decides what survives. A seeded, model-aware
proposer reduces the verified score from $1{,}629{,}315$ to $1{,}449{,}681$ ($-11.0\%$) at $n_p = 6$
and from $2{,}076{,}774$ to $1{,}941{,}281$ ($-6.5\%$) at competition scale ($n_p = 10$), with every
promoted candidate passing the frozen fuzz test. Search-based proposers (tabu, GA, annealing) then
reduce the $n_p = 6$ score to $1{,}402{,}426$ ($-14.0\%$ overall). An open-weight LLM identifies the
same direction as the search proposers but fails to find the feasible combination at $n_p = 6$; at
$n_p = 10$ it finds a different kind of win (fewer set bits in the coefficient constants). A hybrid
proposer (LLM direction + search repair) promotes a further polynomial refit at $n_p = 10$, reaching
$1{,}939{,}830$ ($-6.6\%$ overall) --- the submission I report. A tabu search run at $n_p = 10$
finds a substantially better candidate ($1{,}819{,}124$, $-12.4\%$ overall), which I report as a
finding but do not submit because it consumes most of the error headroom (err/tol 0.952 vs 0.734).
A self-reprompting proposer shows the LLM can diagnose its own mistakes arithmetically but cannot
yet beat the champion. I argue the two are complementary, and that fine-tuning the LLM on
quantum-circuit optimization traces is a promising direction. I also show the $n_p = 6$ optimum does
\emph{not} transfer to $n_p = 10$, and that the exact model is cheap enough ($\sim$1.5\,s) to run the
loop directly at competition scale.
\end{abstract}

\section{Introduction}

Compiling an optimized fault-tolerant quantum algorithm requires navigating a large design space of
arithmetic decompositions, ancilla-management schedules, and precision trade-offs. Automated circuit
optimizers~\cite{kissinger2020,xu2022,ruiz2025} rewrite small subcircuits into equivalent ones with
fewer gates, but they preserve the exact unitary: they cannot change the algorithm, its
approximations, or its error budget. AI coding agents~\cite{novikov2025} can automate this search if
a fast test harness checks each candidate and scores its resource cost in a closed loop. For general
quantum circuits, checking a candidate against a target unitary is QMA-complete~\cite{janzing2005}.
Fortunately, the subroutines that dominate fault-tolerant cost use only reversible classical gates,
diagonal phase gates, and measurement-based uncomputation --- structure that lets a classical
simulator check approximate correctness on sampled computational basis inputs. This pattern was
exploited to improve quantum cryptanalysis circuits~\cite{babbush2026}; the \emph{ecdsa.fail}
challenge showed over 100 participants, most without a quantum background, roughly halving Toffoli
counts with AI coding agents~\cite{long2026}. Google's Kaggle competition extends the workflow to
three benchmarks~\cite{khattar2026}; this work focuses on Benchmark~I, the inverse-square-root
phasing subroutine bottlenecking first-quantized simulations of the Coulomb operator for inertial
confinement fusion~\cite{rubin2024}.

Inertial confinement fusion (ICF) compresses a fuel capsule with lasers to ignite a
self-sustaining burn. Designing the capsule requires simulating how energetic alpha particles deposit
energy in the warm-dense fuel --- the \emph{stopping power} --- governed by the Coulomb interaction.
Classical simulation is hard (partially degenerate, strongly coupled fuel); quantum simulation is a
natural fit. The dominant cost in a first-quantized Coulomb simulation is the coherent evaluation of
$1/\sqrt{x}$, where $x$ is the squared particle distance: the Trotterized time-evolution applies a
phase $\exp(2\pi i / \sqrt{x})$ once per particle pair per Trotter step. Rubin et al.~\cite{rubin2024}
showed that 24 bits of relative error suffice and that the $1/\sqrt{x}$ subroutine dominates the
Toffoli count.

Main contributions:
\begin{enumerate}
  \item A self-contained description of the reference $1/\sqrt{x}$ kickmix circuit: gate set,
        Horner-rule polynomial evaluation, the normalize--guess--refine--phase pipeline, and the
        five bit-widths and eight coefficients that parameterize it.
  \item A reusable harness closing the propose--verify--promote loop around the competition's frozen
        verifier, with a pluggable proposer (seeded random search, an OpenAI-compatible LLM
        endpoint, or manual prompt/response files).
  \item An exact fixed-point model as a millisecond-scale pre-filter, rejecting candidates that
        overflow a register or exceed the $2^{-24}$ relative-error bound before any simulation.
  \item A discussion of Google's kickmix library --- its struct-of-arrays/SIMD design, the builder
        and simulator API the reference circuit is built from, and the strengths and limitations I
        observed while putting it inside a closed loop.
  \item A comparison of generative AI (open-weight LLM) vs.\ classical optimization (simulated
        annealing, (1+1)-ES, tabu, GA) as proposers, showing complementarity: the LLM identifies the
        direction but not the feasible combination; search finds the combination but has no semantic
        guidance.
  \item A hybrid proposer (LLM direction + search repair) and a self-reprompting (reflect) proposer,
        showing the LLM diagnoses its own mistakes arithmetically but cannot yet beat the champion;
        fine-tuning on optimization traces is a promising direction.
  \item A tabu run at $n_p = 10$ finding a much better candidate than the LLM/hybrid champions
        ($1{,}819{,}124$ vs $1{,}939{,}830$); reported as a finding, but I submit the hybrid
        champion, which retains far more error headroom (err/tol 0.734 vs 0.952).
  \item Measured results at $n_p = 6$ and $n_p = 10$, including the failure of the reduced-width
        optimum.
\end{enumerate}

\section{Background: kickmix circuits and fuzz testing}

A \emph{kickmix} circuit is built from (i) reversible classical gates (Toffoli, CNOT, X, \dots),
(ii) diagonal phase gates (\texttt{Z\_POW}), and (iii) measurement-based uncomputation (\texttt{HMR}
plus a classically controlled phase fixup). Each computational-basis input maps to a single output
bitstring with a phase, so a candidate can be checked by \emph{fuzz testing}: run it on many inputs
and confirm (a) the input register is restored, (b) every scratch qubit returns to $|0\rangle$, and
(c) the tracked phase matches the target within tolerance. The verifier seeds its PRNG from the
SHA-256 of the submitted \texttt{.kmb} file combined with a competition salt (Fiat--Shamir~\cite{fiat1987,khattar2026}), so verification is
non-interactive, deterministic, and reproducible.

The score is
\begin{equation}
  S = Q \times C, \qquad C = \text{Toffoli} + T/4,
\end{equation}
where non-Clifford \texttt{Z\_POW} rotations are priced analytically by mixed fallback synthesis at
$0.56\log_2(1/\epsilon) + 5.3$ $T$-gates~\cite{kliuchnikov2023}. The reference implementation uses
$Q = 260$ qubits, $7{,}735$ Toffoli gates, $1$ $T$ gate, and $37$ non-Clifford rotations, giving
$C = 7{,}988$ and $S = 2.08 \times 10^6$, with worst-case relative error $2.84 \times 10^{-8} =
2^{-25.07}$~\cite{khattar2026}.

This paper is not a study of kickmix as a library --- it is an optimization study that happens to
live entirely inside kickmix's abstractions, so it is worth stating what that substrate is and what
it makes cheap and expensive.

\subsection{kickmix: Google's circuit library inside Qualtran}

Kickmix is an open-source, C++20-with-Python-bindings package released alongside the competition,
bundled inside Qualtran~\cite{khattar2026,harrigan2023}. Its purpose is narrow: to let humans and AI
agents iterate on very large circuits --- on a single CPU core it builds at $2\times10^{7}$
instructions/s and simulates at $6.0\times10^{10}$ instructions/s, constructing an 86\,M-gate
Decoded Quantum Interferometry circuit in under 5 seconds and checking 102,400 syndrome-decoder shots
in 150 seconds --- which is what makes an agentic compile loop possible. It is explicitly \emph{not}
a general-purpose quantum simulator: kickmix tracks only computational basis amplitudes and a 128-bit
fixed-point phase accumulator per shot, which is exact for the kickmix gate set but meaningless
outside it.

\paragraph{Design.} Kickmix is built around two principles: performance at every layer, and a builder
API expressive enough that end-to-end algorithms stay compact. Performance comes from a
struct-of-arrays circuit representation: a byte array of opcodes (\texttt{OpType}) with bit flags
indicating which operand arrays are active, alongside separate arrays for 1-, 2-, and 3-qubit
arguments, classical target/condition bits, and rotation angles. Saving/loading \texttt{.kmb} transfers
each array as a contiguous binary block (no per-gate text). During simulation, 64--512 independent
trajectories are bit-packed across CPU SIMD registers so each instruction updates a whole batch of
shots in parallel --- except \texttt{Z\_POW}, which must scan the active shot mask and add its angle
into each trajectory's 128-bit fixed-point phase accumulator sequentially, since phases are not single
bits. This is why \texttt{Z\_POW} counts as the odd one out in the pricing model, and why the
competition prices it separately via mixed fallback synthesis at $0.56\log_2(1/\epsilon) + 5.3$
$T$-gates~\cite{kliuchnikov2023}.

\paragraph{The builder API.} \texttt{CircuitBuilder} is the central object; it allocates qubits from a
bounded pool, emits operations, and can finish the circuit into an immutable \texttt{km.Circuit} via
\texttt{finish\_circuit()}. Four abstractions remove the boilerplate that otherwise dominates
measurement-based uncomputation circuits: (i) automatic downgrading of classically controlled gates to
lower-cost instructions, dropping no-ops on \texttt{False} controls, with block-scoped classical
conditions; (ii) NumPy-style broadcasting --- primitive gates accept \texttt{km.array} registers as
well as single wires; (iii) dynamic workspace allocation, so subroutines request and release scratch
qubits locally within a configurable budget, and freed qubits are reused by later allocations; and
(iv) a library of standard fault-tolerant subroutines with paired compute/measurement-based uncompute
variants --- temporary-AND (\texttt{init\_and}/\texttt{del\_and}), QROM lookups, adders, comparators,
GF$(2^m)$ arithmetic (\texttt{km.GF2Field}), and unary iteration (\texttt{km.UnaryIterationCursor}).
\texttt{Circuit.operation\_statistics()} reports instruction counts (Toffoli-like, non-Clifford,
\texttt{Z\_POW}); \texttt{Circuit.num\_qubits} and \texttt{Circuit.reaction\_depth()} report width
and depth, and kickmix also ships inspection utilities that emit circuit diagrams and interactive
SVG flame charts (the figures in this paper). \texttt{km.Simulator(batch\_size)} interleaves
circuit execution with shot outcomes and phase accumulation; \texttt{mark(name)} annotates regions,
consumed by the flame-chart renderer.

The reference $1/\sqrt{x}$ circuit is exactly this style of program: one \texttt{CircuitBuilder}
constructs the whole pipeline, using \texttt{init\_and} for every AND of a control with an address or
data bit, \texttt{gf2\_iadd} to XOR polynomial coefficients into the coefficient registers under the
interval selectors, \texttt{left\_rotate}/\texttt{right\_rotate} to shift the even/odd bit lanes of
$x$, and \texttt{iadd}/\texttt{isub} for the Horner steps and the Newton--Raphson correction. The
whole reference circuit is about 400 lines of Python --- remarkable density compared with
the same algorithm written against a general gate-level library.

\paragraph{What kickmix makes cheap.} Construction and simulation are fast; the 7{,}735-Toffoli
reference builds and passes \texttt{verify\_submission\_invsqrt.py} in seconds on one core. Batched
SIMD simulation means 64 shots per $x$ is not much slower than 1 shot per $x$; my full 64-shot pass
at $n_p = 10$ takes hours only because the input domain is large ($3.1 \times 10^6$ values of $x$),
not because each shot is expensive. The fixed-point phase accumulator is exact for the kickmix gate
set, so the simulator is a faithful stand-in for the frozen verifier, not an approximation to it.

\paragraph{What kickmix makes awkward, and the limits I hit.} The API is powerful but not
beginner-facing: the downgrade rules and block-scoped conditions change which instruction is emitted
for a given builder call depending on \emph{static} knowledge (a \texttt{False} control becomes a
no-op; a classically controlled gate becomes cheaper than a quantum-controlled one), so two
superficially identical subroutines can emit very different circuits, and the emitted circuit is only
inspectable through \texttt{Circuit.operation\_statistics()} and the diagram renderers, not through a
structured IR. Debugging a wrong candidate therefore means reading the flame graph and the operation
histogram, not inspecting a gate list. The \texttt{Z\_POW} pricing is an external convention, not a
kickmix mechanism --- kickmix emits \texttt{Z\_POW} gates; the cost model prices them analytically ---
so a candidate can reduce \texttt{Z\_POW} count and \emph{increase} the analytic $T$-count through a
different rotation precision. The workspace allocator is a shared, bounded pool: requesting too much
scratch fails late (at \texttt{alloc\_qubits}) rather than with a useful static message. And the
simulator's strengths are also its limits --- because it only tracks computational basis states and
phases, it cannot detect errors that would only appear as coherent interference, and it cannot execute
any gate outside the kickmix set. For the present work these limits did not bind: every candidate I
built was inside the kickmix set, and the frozen fuzz-test verifier is the only ground truth I
needed. But they do bound what ``kickmix'' means as a foundation for future fault-tolerant circuit
design, and they shaped this project: the exact fixed-point model I added in front of the verifier
is essentially a second, arithmetic-only simulator, because kickmix's simulator is fast but not
\emph{explanatory} --- it tells you a candidate failed, not why.

\subsection{The kickmix gate set}

\begin{description}[style=nextline]
  \item[\texttt{init\_and} / \texttt{del\_and}] \texttt{init\_and} resets a target to $|0\rangle$ and
        applies CCX ($t \leftarrow c_1 \wedge c_2$). \texttt{del\_and} uncomputes it: \texttt{HMR} on
        $t$, then a classically controlled CZ if the outcome was 1. This
        \emph{measurement-based uncomputation} avoids a second Toffoli; the phase is tracked
        classically instead.
  \item[\texttt{iadd} / \texttt{isub}] In-place add/subtract of a constant or
        register, optionally controlled. Used for Horner steps and the Newton--Raphson correction.
  \item[\texttt{gf2\_iadd}] In-place XOR (GF($2^m$) addition). Used to load polynomial coefficients
        into coefficient registers under the interval selectors.
  \item[\texttt{left\_rotate} / \texttt{right\_rotate}] Cyclic permutation of a register's qubits.
        Used by the normalizer to shift the even/odd bit lanes of $x$ left by one per leading zero
        pair.
  \item[\texttt{HMR}] X-basis measurement and Z-basis reset; outcome stored in a classical bit.
  \item[\texttt{Z\_POW}] Diagonal phase $\mathrm{diag}(1, e^{2\pi i \theta})$; the only
        non-Clifford gate kind in the $1/\sqrt{x}$ subroutine, priced via synthesis.
  \item[\texttt{CSWAP}] Controlled swap; arises in the compiled output from controlled rotations and
        moves leading zero pairs out of the way in the normalizer.
  \item[\texttt{unary\_iteration}] A library cursor stepping through an address register, yielding a
        match qubit ON exactly where the address equals the current value. Supported via
        \texttt{km.UnaryIterationCursor}; this reference circuit instead builds its interval
        selectors by hand from ANDs feeding \texttt{gf2\_iadd}.
\end{description}

\subsection{What a Horner gate is}

The polynomial initial guess is evaluated by \emph{Horner's rule}, rewriting a cubic
$p(d) = c_0 - c_1 d + c_2 d^2 - c_3 d^3$ as $p(d) = c_0 - d\,(c_1 - d\,(c_2 - d\,c_3))$ --- three
multiplications instead of six. Each multiplication is a \emph{column-truncated multiplier}: for each
bit $m$ of $d$, add $c$ shifted by $m$ into an accumulator controlled by that bit, keeping only the
precision the result needs. Each controlled addition is an \texttt{\_add\_row} call (AND the control
with source bits into scratch, add, uncompute the ANDs by measurement). The three Horner steps
dominate the Toffoli count.

\section{The $1/\sqrt{x}$ subroutine in detail}

\begin{figure}[t]
  \centering
  \includegraphics[width=\textwidth]{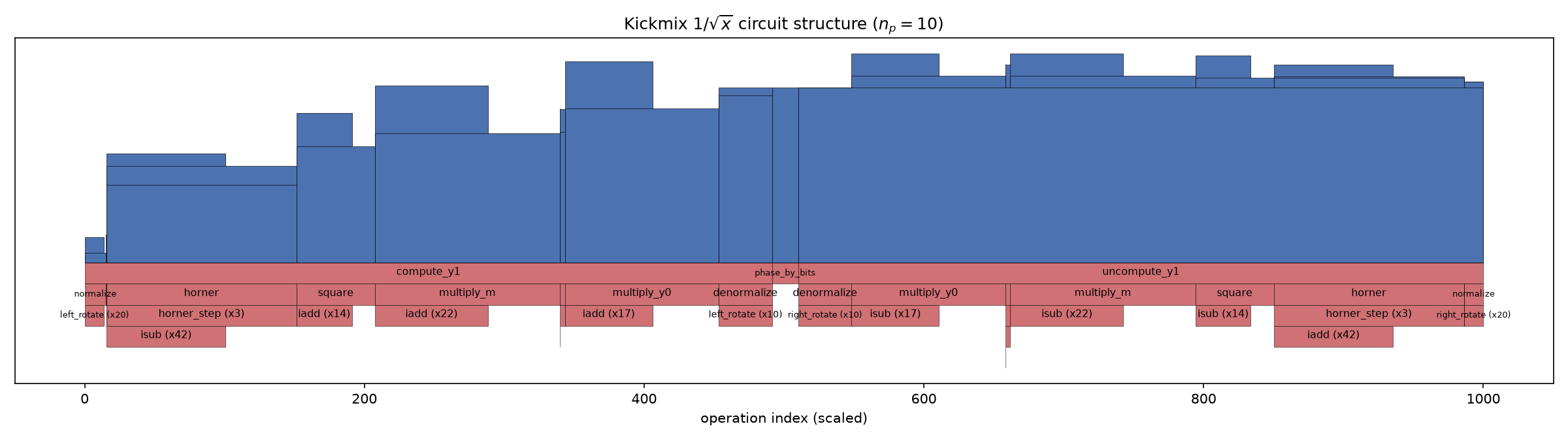}
  \caption{Flame chart of the reference circuit at $n_p = 10$ (260 qubits, 62{,}160 operations,
  7{,}735 Toffolis, depth 4{,}005). A compute--phase--uncompute pipeline: \texttt{compute\_y1},
  \texttt{phase\_by\_bits}, \texttt{uncompute\_y1}.}
  \label{fig:flame}
\end{figure}

The reference circuit computes $1/\sqrt{x}$ for every $x \in [1, 3{,}133{,}452]$ ($n_p = 10$, 22-bit
input) and applies the phase. It is a compute--phase--uncompute pipeline: compute
$y \approx 1/\sqrt{x}$, apply a phase proportional to $y$, then uncompute to restore scratch qubits,
leaving the input register intact. Figure~\ref{fig:flame} shows the subroutine structure.

\subsection{Stage 1: Normalize}

The circuit shifts leading \emph{pairs} of zeros of $x$ into a unary register $s$, so
$x_{\text{norm}} = x \cdot 2^{2s} \in [1, 4)$ (pairs, because the polynomial is defined on $[1, 4)$
and Newton--Raphson converges from there). Shift count $s$ is stored in unary in \texttt{flags}.
The normalizer uses \texttt{left\_rotate} on the even/odd lanes controlled by each flag, plus
\texttt{CSWAP}. Afterwards $x$ holds $x_{\text{norm}}$ and the flags hold $s$.

\subsection{Stage 2: Initial guess (piecewise cubic)}

A polynomial approximation $y_0 \approx 1/\sqrt{x_{\text{norm}}}$ is computed on $[1, 4)$. The
polynomial is piecewise cubic on $[1, 2]$ split at $3/2$, rescaled to $[2, 4)$ via
$1/\sqrt{2u} = (1/\sqrt{2}) \cdot (1/\sqrt{u})$. The four cases (selected by the top three bits of
$x_{\text{norm}}$) are: $[1, 3/2)$ poly $A$; $[3/2, 2)$ poly $B$; $[2, 3)$ $A$ rescaled; $[3, 4)$ $B$
rescaled. \texttt{\_select\_interval} computes three selector qubits; coefficients are loaded into four
coefficient registers by \texttt{\_load\_coefficients} (XORed under the selectors); the polynomial is
evaluated by Horner's rule. The result $y_0$ is left in the \texttt{c0} register.

\subsection{Stage 3: Newton--Raphson}

One Newton--Raphson step refines $y_0$:
\begin{equation}
  y_1 = \frac{y_0}{2}\left(3 - x_{\text{norm}} y_0^2\right).
\end{equation}
The circuit computes $y_0^2$ (\texttt{\_square}), $z = x_{\text{norm}} y_0^2$ (\texttt{\_multiply\_m}),
$3 - z$ (\texttt{\_correct}), $p = y_0(3 - z)$ (\texttt{\_multiply\_y0}), and $y_1 = p/2$. It then
denormalizes by $2^s$ (\texttt{\_denormalize}: one unary-controlled shift per flag) to give
$y_1 \approx 1/\sqrt{x}$.

\subsection{Stage 4: Phase kickback and uncomputation}

\texttt{\_phase\_by\_bits} applies, for each bit $j$ of $y_1$, a \texttt{Z\_POW} with exponent
$2^{j-F}$ on that qubit --- the only non-Clifford gates in the subroutine, each priced via synthesis. $y_1$ is then uncomputed by running
Stages 1--3 in reverse, restoring all scratch qubits to $|0\rangle$.

\subsection{The knobs the optimizer turns}

Five fractional bit-widths (\texttt{delta\_bits}, \texttt{coef\_bits}, \texttt{square\_bits},
\texttt{product\_bits}, \texttt{result\_bits}) and eight cubic coefficients (\texttt{poly\_a},
\texttt{poly\_b}). These are the only degrees of freedom; the verifier, cost accountant, and
reference circuit are frozen.

\section{Approach: generative AI + classical optimization}

The design space is small but treacherous: five integer bit-widths and eight float coefficients,
with a hard feasibility constraint ($2^{-24}$ relative-error bound) invisible without simulation.
I attack it with a generative model proposing semantically motivated changes and classical
optimizers searching the joint space with the exact model as a filter.

\subsection{The closed loop}

\begin{center}
\texttt{propose} $\rightarrow$ \texttt{validate} $\rightarrow$ \texttt{model screen} $\rightarrow$
\texttt{build} $\rightarrow$ \texttt{screen verify} $\rightarrow$ \texttt{full verify} $\rightarrow$
\texttt{promote}.
\end{center}

\paragraph{Frozen verifier.} The competition's \texttt{verify\_submission\_invsqrt.py} is imported,
never modified. Every $x \in [1, \max x]$ is simulated \texttt{shots\_per\_x} times; register
restoration, scratch return to $|0\rangle$, and phase within $\mathrm{tol}(x) = 2^{-24}/\sqrt{x}$
turns are all required. A candidate is promoted only if it passes \emph{and} scores strictly lower.

\paragraph{Exact fixed-point model.} A bit-exact classical model of the circuit's arithmetic is used
as a pre-filter: $\sim$6\,ms at $n_p = 6$, $\sim$1.5\,s at $n_p = 10$; rejects register overflow and
worst-case relative error $> 2^{-24}$. Without it, every candidate would cost a full simulation.

\subsection{The proposers}

\paragraph{Generative AI.} The \texttt{llm} proposer talks to any OpenAI-compatible
\texttt{/chat/completions} endpoint via stdlib \texttt{urllib}. It is given the champion's PARAMS,
static cost, exact model-screen result, and recent proposal history; it must reply with a JSON full
replacement PARAMS dict. It is told the champion's headroom and which parameter values were already
rejected. Its strength is \emph{semantic reasoning} (e.g.\ the NR-step product lies in $[0, 16)$ and
needs only 4 integer bits; fewer set bits reduce constant-loading Toffolis); its weakness is
\emph{feasibility} --- it cannot evaluate the exact model.

\paragraph{Classical search.} Four search proposers share local moves (\texttt{proposers/\_common.py})
and use the objective $\text{static\_cost} - 3000 \times \text{margin\_bits}$, where
$\text{margin\_bits} = -24 - \log_2(\text{max\_rel\_err})$ (lower cost, more headroom).

\begin{description}
  \item[\texttt{anneal}] Simulated annealing, Metropolis acceptance, geometric cooling
        \cite{kirkpatrick1983,cerny1985}.
  \item[\texttt{cmaes}] (1+1)-ES with 1/5th-rule step-size adaptation on the coefficients
        \cite{rechemberg1973,hansen2001}.
  \item[\texttt{tabu}] Tabu search with short-term memory \cite{glover1986,glover1989}.
  \item[\texttt{ga}] Genetic algorithm, population 12--20, tournament selection, coefficient-set
        crossover, shared mutation \cite{holland1975,goldberg1989}.
\end{description}

The search proposers' strength is \emph{feasibility} (they only propose model-passing candidates);
their weakness is \emph{semantics} (no idea which registers are worth shrinking).

\paragraph{Hybrid.} \texttt{proposers/hybrid.py}: the LLM proposes a \emph{direction} (a partial
PARAMS update plus rationale) and a search repairs it into a feasible, lower-cost candidate. If the
direction is already feasible and better it is returned directly; otherwise the search explores the
neighborhood of the seed; on LLM failure, falls back to pure search from the champion.

\paragraph{Reflect.} \texttt{proposers/reflect.py}: the LLM gets up to \texttt{max\_reflections}
attempts per round; after each failure it receives the exact model verdict
(\texttt{max\_rel\_err\_log2}, \texttt{argmax\_x}, overflow reason, or ``feasible but objective $X$
vs champion $Y$'') and is asked to diagnose and correct. A self-reprompting loop with real feedback,
rather than a search repairing its direction.

\paragraph{Logging.} Every round is appended to \texttt{runs/<run>/log.jsonl}; the champion file is
rewritten only on promotion, previous champion snapshotted first.

\section{Results}

\begin{figure}[t]
  \centering
  \includegraphics[width=0.9\textwidth]{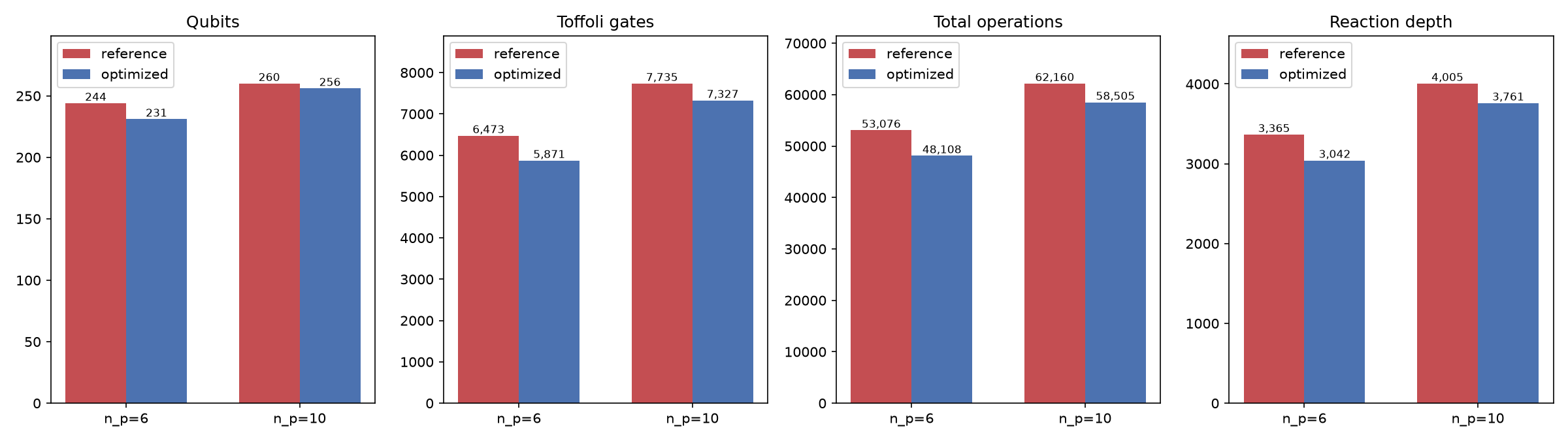}
  \caption{Reference vs.\ optimized circuits at $n_p = 6$ and $n_p = 10$.}
  \label{fig:comparison}
\end{figure}

I ran the loop at $n_p = 6$ (64 shots per $x$) and $n_p = 10$ (1 shot per $x$ during search; full
64-shot pass $\sim$3 hours on 8 cores). All $n_p = 10$ candidates were re-verified at 64 shots per
$x$. The \texttt{random} proposer reached 1{,}449{,}681 at $n_p = 6$ and 1{,}941{,}281 at $n_p = 10$ through three accepted
promotions each (shrinking \texttt{coef}/\texttt{square}/\texttt{result} bits and \texttt{delta} bits respectively), accepting
candidates at the tolerance edge (err/tol up to 0.994 and 0.925) before handing off to the search proposers.
Tables~\ref{tab:search}--\ref{tab:llm_np10} list those promotions;
Table~\ref{tab:comparison} and Figure~\ref{fig:comparison} compare reference vs.\ champions.

\begin{table}[h]
\centering
\small
\begin{tabular}{lrrrrrr}
\toprule
 & Qubits & Toffoli & Ops & Depth & Score & $\Delta$ \\
\midrule
\multicolumn{7}{l}{$n_p = 6$ (64 shots per $x$)} \\
reference & 244 & 6{,}473 & 53{,}076 & 3{,}365 & 1{,}629{,}315 & --- \\
\texttt{random} champion & 234 & 5{,}985 & 48{,}935 & 3{,}092 & 1{,}449{,}681 & $-11.0\%$ \\
\texttt{tabu} champion & 231 & 5{,}871 & 48{,}108 & 3{,}042 & \textbf{1{,}402{,}426} & $-14.0\%$ \\
\midrule
\multicolumn{7}{l}{$n_p = 10$ (64 shots per $x$)} \\
reference & 260 & 7{,}735 & 62{,}160 & 4{,}005 & 2{,}076{,}774 & --- \\
\texttt{random} champion & 256 & 7{,}327 & 58{,}505 & 3{,}761 & 1{,}941{,}281 & $-6.5\%$ \\
\texttt{llm} champion & 256 & 7{,}327 & 58{,}479 & 3{,}761 & 1{,}940{,}295 & $-6.6\%$ \\
\texttt{hybrid} champion & 256 & 7{,}327 & 58{,}509 & 3{,}761 & \textbf{1{,}939{,}830} & $-6.6\%$ \\
\texttt{tabu} champion & 251 & 6{,}989 & 55{,}459 & 3{,}556 & 1{,}819{,}124 & $-12.4\%$ \\
\bottomrule
\end{tabular}
\caption{Reference vs.\ optimized circuits. The $n_p = 10$ submission is the \texttt{hybrid} candidate
(promoted into \texttt{candidates/champion\_np10.py}), a polynomial refit on top of the LLM's
promotion. The \texttt{tabu} candidate scores lower but consumes most of the error headroom
(err/tol 0.952 vs 0.734), so I submit the hybrid champion.}
\label{tab:comparison}
\end{table}

\begin{table}[h]
\centering
\small
\begin{tabular}{lrrrrr}
\toprule
 & \texttt{delta} & \texttt{coef} & \texttt{square} & \texttt{product} & \texttt{result} \\
\midrule
reference ($n_p{=}6$) & 14 & 17 & 28 & 28 & 29 \\
\texttt{tabu} champion ($n_p{=}6$) & 12 & 16 & 27 & 26 & 27 \\
\midrule
reference ($n_p{=}10$) & 14 & 17 & 28 & 28 & 29 \\
\texttt{random} champion ($n_p{=}10$) & 12 & 17 & 28 & 27 & 28 \\
\texttt{llm} champion ($n_p{=}10$) & 12 & 17 & 28 & 27 & 28 \\
\texttt{hybrid} champion ($n_p{=}10$) & 12 & 17 & 28 & 27 & 28 \\
\texttt{tabu} champion ($n_p{=}10$) & 12 & 16 & 27 & 27 & 28 \\
\bottomrule
\end{tabular}
\caption{Fractional bit-widths of the pipeline registers. The $n_p = 6$ champion shrinks every register
by 1--2 bits. The $n_p = 10$ \texttt{random}/\texttt{llm}/\texttt{hybrid} champions differ from
\texttt{random} only in the polynomial coefficients; the \texttt{tabu} champion shrinks
\texttt{coef\_bits} 17$\to$16 and \texttt{square\_bits} 28$\to$27 plus a refit onto the $2^{-16}$ grid.
Coefficients are listed in Table~\ref{tab:poly}.}
\label{tab:bitwidths}
\end{table}

\begin{table}[h]
\centering
\footnotesize
\begin{tabular}{lrrrr}
\toprule
 & $c_0$ & $c_1$ & $c_2$ & $c_3$ \\
\midrule
\multicolumn{5}{l}{\texttt{poly\_a} (on $[1, 1.5]$)} \\
reference & 0.9999413 & 0.4960989 & 0.3326111 & 0.1487676 \\
\texttt{llm} champion & 0.9998932 & 0.4960938 & 0.3325195 & 0.1487488 \\
\texttt{hybrid} champion & 0.9998779 & 0.4955978 & 0.3313980 & 0.1482849 \\
\texttt{tabu} champion & 0.9998779 & 0.4957123 & 0.3312988 & 0.1481934 \\
\midrule
\multicolumn{5}{l}{\texttt{poly\_b} (on $[1.5, 2]$)} \\
reference & 0.8164852 & 0.2713652 & 0.1275615 & 0.0447530 \\
\texttt{llm} champion & 0.8164825 & 0.2713623 & 0.1275610 & 0.0447363 \\
\texttt{hybrid} champion & 0.8164749 & 0.2712631 & 0.1274185 & 0.0448761 \\
\texttt{tabu} champion & 0.8164062 & 0.2713402 & 0.1274414 & 0.0446777 \\
\bottomrule
\end{tabular}
\caption{Cubic polynomial coefficients: reference vs.\ the $n_p = 10$ champions. The LLM replaced the
reference coefficients with 17-bit-exact integers having 9 fewer set bits; the hybrid then refit onto
the $2^{-17}$ grid (\texttt{poly\_a[0]} $= 0.9998779296875 = 1 - 2^{-13}$); the tabu champion refit onto
the $2^{-16}$ grid. The $n_p = 6$ champion uses slightly different coefficients.}
\label{tab:poly}
\end{table}

\begin{table}[h]
\centering
\small
\begin{tabular}{llrrrr}
\toprule
Proposer (seed) & Round & Qubits & Toffoli & Score & err/tol \\
\midrule
\texttt{anneal} (0) & 1 & 233 & 5909 & 1{,}424{,}679 & 0.936 \\
\texttt{anneal} (1) & 1 & 234 & 5871 & 1{,}422{,}871 & 0.932 \\
\texttt{anneal} (2) & 1 & 233 & 5909 & 1{,}423{,}146 & 0.889 \\
\texttt{ga} (0) & 1 & 233 & 5829 & 1{,}406{,}562 & 0.888 \\
\texttt{tabu} (0) & 1 & 233 & 5829 & 1{,}407{,}188 & 0.920 \\
\texttt{tabu} (1) & 1 & 233 & 5829 & 1{,}407{,}023 & 0.935 \\
\texttt{tabu} (1) & 2 & 233 & 5829 & 1{,}406{,}961 & 0.904 \\
\texttt{tabu} (1) & 3 & 231 & 5871 & 1{,}403{,}039 & 0.895 \\
\texttt{tabu} (2) & 1 & 231 & 5871 & 1{,}403{,}027 & 0.904 \\
\texttt{tabu} (2) & 2 & 231 & 5871 & \textbf{1{,}402{,}426} & 0.851 \\
\bottomrule
\end{tabular}
\caption{Search-based promotions at $n_p = 6$, starting from the $n_p = 6$ \texttt{random} champion
(1{,}449{,}681). The \texttt{tabu} (2) round-2 candidate was promoted into \texttt{candidates/champion.py}.}
\label{tab:search}
\end{table}

\begin{table}[h]
\centering
\small
\begin{tabular}{llrrrr}
\toprule
Proposer (seed) & Round & Qubits & Toffoli & Score & err/tol \\
\midrule
\texttt{llm} (1) & 1 & 256 & 7327 & \textbf{1{,}940{,}295} & 0.798 \\
\midrule
\texttt{hybrid} (0) & 1 & 256 & 7327 & \textbf{1{,}939{,}830} & 0.734 \\
\texttt{hybrid} (1) & 1 & 256 & 7327 & \textbf{1{,}939{,}830} & 0.734 \\
\texttt{hybrid} (2) & 1 & 256 & 7327 & \textbf{1{,}939{,}830} & 0.734 \\
\midrule
\texttt{tabu} (0) & 1 & 251 & 6989 & \textbf{1{,}819{,}124} & 0.952 \\
\texttt{tabu} (1) & 1 & 251 & 6989 & 1{,}820{,}453 & 0.952 \\
\texttt{tabu} (2) & 1 & --- & --- & --- & --- \\
\bottomrule
\end{tabular}
\caption{Promotions at $n_p = 10$ (re-verified at 64 shots per $x$), starting from the \texttt{random}
champion. \texttt{llm}: 17-bit-exact coefficient integers with 9 fewer set bits (constant-loading
Toffolis, $\le 12$ ulps deviation). \texttt{hybrid}: all three seeds converged to the same polynomial
refit onto the $2^{-17}$ grid; the LLM's bit-width directions were all infeasible (only $\sim$0.08 bits
headroom) and were repaired by the search into the refit; the gain came from the refit move, seeded by
the LLM's direction. \texttt{tabu}: seed 0 promoted a candidate with \texttt{coef\_bits} 17$\to$16,
\texttt{square\_bits} 28$\to$27, and a $2^{-16}$ refit (seed 1 near-identical; seed 2 found nothing).
The seed-0 candidate was promoted into \texttt{candidates/champion\_np10.py}.}
\label{tab:llm_np10}
\end{table}

\begin{table}[h]
\centering
\small
\begin{tabular}{lrrr}
\toprule
Gate & Reference & \texttt{tabu} champion & $\Delta$ \\
\midrule
CCX (Toffoli) & 6{,}029 & 5{,}451 & $-9.6\%$ \\
CX & 24{,}326 & 22{,}032 & $-9.4\%$ \\
CZ & 5{,}865 & 5{,}291 & $-9.8\%$ \\
HMR & 5{,}869 & 5{,}295 & $-9.8\%$ \\
X & 3{,}996 & 3{,}664 & $-8.3\%$ \\
CSWAP & 444 & 420 & $-5.4\%$ \\
Z\_POW & 36 & 34 & $-5.6\%$ \\
\bottomrule
\end{tabular}
\caption{Gate-count breakdown at $n_p = 6$. Reduction is broad-based (every class $-5$ to $-10\%$),
because the champion uses narrower registers throughout.}
\label{tab:gates}
\end{table}

All promoted moves were \emph{precision} or \emph{polynomial} moves: shrinking fractional bit-widths
removes Toffolis from the column-truncated multipliers; refitting the polynomial onto a coarser grid
reduces constant-loading Toffolis. The $n_p = 6$ run cut the verified score by $11.0\%$, the search
proposers a further $3.3\%$ (to 1{,}402{,}426); the $n_p = 10$ run cut it by $6.5\%$, the LLM a
polynomial move (fewer set bits), the hybrid another polynomial refit ($-6.6\%$ overall), and tabu a
combined move ($\texttt{coef\_bits}$ 17$\to$16, $\texttt{square\_bits}$ 28$\to$27, $2^{-16}$ refit,
$-12.4\%$ overall). The $n_p = 6$ optimum is \emph{not} safe at $n_p = 10$ (worst-case error
$2^{-23.54} > 2^{-24}$); the $n_p = 10$ optimum passes at both widths.

\section{Discussion}

\paragraph{Why the $n_p = 6$ optimum does not transfer.} The error budget is dominated by the
column-truncated multipliers, whose relative error grows with operand width; a register budget safe at
14 bits is not safe at 22 bits. Reduced-width proxies are useful for \emph{screening} but not
\emph{certifying}; the harness therefore supports running the loop directly at $n_p = 10$, where the
model screen costs 1.5\,s and a 1-shot verification $\sim$3 minutes.

\paragraph{What the LLM is good at, and what it is not.} Its proposals were semantically motivated:
it argued that $x y_0^2 \in [0, 16)$ needs only 4 integer bits, and that fewer set bits reduce
constant-loading Toffolis --- both correct. But it cannot evaluate the exact model, so it guessed at
the error budget and was wrong: its precision shrinks were rejected by the model screen every time at
$n_p = 6$. Its one promotion ($n_p = 10$) was a \emph{polynomial} move --- fewer set bits in the
coefficient constants --- which does not consume error headroom, because coefficients are rounded to
integers times $2^{-\texttt{coef\_bits}}$ inside the circuit anyway. This is the kind of win the LLM
is uniquely suited to find: reasoning about the \emph{encoding} of constants, not the error budget.

\paragraph{What the search proposers are good at, and what they are not.} They found the
\emph{feasible combination} of precision shrinks the LLM could not, exploring the joint space with the
exact model as a filter: shrinking \texttt{delta\_bits}, \texttt{product\_bits},
\texttt{result\_bits} while growing \texttt{square\_bits} and refitting the polynomial passes the
bound. But they had no semantic guidance --- they found the combination by search, not reasoning.
\texttt{tabu} was most effective (promoted in all three seeds at $n_p = 6$, and found the best
$n_p = 10$ candidate by a wide margin), because its short-term memory prevented re-proposing failing
candidates.

\paragraph{The two are complementary.} The LLM identified the \emph{direction} (shrink
\texttt{delta\_bits} and \texttt{product\_bits}); the search proposers found the \emph{feasible
combination}. Neither alone was sufficient. The LLM's win (set-bit minimization) is inexpressible in
the search move set; the search's wins (coordinated multi-register shrinks) are unreachable by the
LLM. The hybrid confirmed this in practice: all three seeds converged to the same refit, with the
LLM's bit-width directions repaired away by the search --- the gain came from the refit move, seeded
by the LLM's direction. The reflect proposer showed the LLM can diagnose its own mistakes arithmetically
(NR-step amplification and LSB quantization), but could not beat the champion in my smoke test ---
the bottleneck is proposing a genuinely better candidate, not the feedback loop. The tabu $n_p = 10$
run then found a substantially better candidate ($1{,}819{,}124$ vs $1{,}939{,}830$), a reminder that
classical optimization remains the strongest proposer at competition scale.

\paragraph{Limits.} The \texttt{random} proposer is a local search and stalls once its neighborhood
is exhausted. The \texttt{llm} proposer can express structural changes (polynomial degrees, split
points, uncomputation strategies) the search cannot, but found only one feasible combination. The
search objective is a proxy (static cost plus a margin bonus), not the verified score; the verifier is
called only on the final candidate. The GA proposer had a population-collapse bug (the per-generation
refill loop could spin forever), fixed by bounding refill attempts. The hybrid's LLM directions were
all infeasible ($\sim$0.08 bits headroom); the search repaired them into a refit.

\paragraph{Future work: fine-tuning on optimization traces.} The LLM's failures are systematic, not
random: it consistently overestimates the error budget, proposes locally infeasible shrinks, and
cannot evaluate the exact fixed-point model. These are exactly the errors fine-tuning on
(champion, proposal, model verdict) traces could correct --- the harness already logs every round to
\texttt{log.jsonl}, a ready-made training set. A fine-tuned model could learn (i) the error-budget
arithmetic (NR amplification, LSB quantization, truncation error growth with operand width), (ii) the
constant encodings (set-bit minimization, $2^{-\texttt{coef\_bits}}$ grid alignment), and (iii) the
pipeline structure (which registers are on the critical path). I expect it to close the gap between
semantic reasoning and feasibility, and to find structural changes the search proposers cannot
express. The reflect proposer is the natural evaluation harness.

\section{Conclusion}

Fast classical verification turns circuit compilation into a search problem an AI agent can attack.
I built a harness around the competition's frozen verifier, added an exact fixed-point model as a
millisecond-scale pre-filter, and verified improvements of $14.0\%$ ($n_p = 6$: $1{,}629{,}315 \to
1{,}402{,}426$) and $6.6\%$ ($n_p = 10$: $2{,}076{,}774 \to 1{,}939{,}830$) over the reference
circuit. Two lessons: the reduced-width proxy is not a faithful surrogate --- the exact model is
cheap enough to run the loop at competition scale --- and the LLM and search proposers are
complementary (direction vs.\ feasible combination; different kinds of wins). The hybrid proposer
promoted a further refit at $n_p = 10$; the reflect proposer showed the LLM can diagnose its own
mistakes but not yet beat the champion; a tabu run found a substantially better candidate
($1{,}819{,}124$) which I report but do not submit (err/tol 0.952 vs 0.734). The natural next step
is fine-tuning the LLM on the harness's (champion, proposal, verdict) traces. The harness is reusable
for the other two benchmarks and for further agentic search.


\begin{thebibliography}{9}
\bibitem{khattar2026} T.~Khattar, N.~C. Rubin, C.~Gidney, M.~Broughton, G.~H. Low, and R.~Babbush,
  Leveraging verifiable structure in quantum circuits to find more efficient compilations with
  agentic AI, arXiv:2610.23832 (2026).
\bibitem{harrigan2023} M.~P. Harrigan, T.~Khattar, C.~Yuan, A.~Peduri, N.~Yosri, F.~D. Malone,
  R.~Babbush, and N.~C. Rubin, Expressing and analyzing quantum algorithms with Qualtran,
  arXiv:2409.04643 (2024).
\bibitem{rubin2024} N.~C. Rubin et al., Quantum computation of stopping power for inertial fusion
  target design, Proc. Natl. Acad. Sci. 121, e2317772121 (2024).
\bibitem{babbush2026} R.~Babbush et al., Securing elliptic curve cryptocurrencies against quantum
  vulnerabilities: resource estimates and mitigations (2026).
\bibitem{long2026} J.~Long et al., Efficient record-and-replay arithmetic for quantum
  elliptic-curve point addition (2026).
\bibitem{novikov2025} A.~Novikov et al., AlphaEvolve: A coding agent for scientific and algorithmic
  discovery, arXiv:2506.13131 (2025).
\bibitem{kissinger2020} A.~Kissinger and J.~van de Wetering, Reducing the number of non-Clifford
  gates in quantum circuits, Phys. Rev. A 102, 022406 (2020).
\bibitem{xu2022} M.~Xu et al., Quartz: superoptimization of quantum circuits, PLDI (2022).
\bibitem{ruiz2025} F.~J.~R. Ruiz et al., Quantum circuit optimization with AlphaTensor, Nature
  Machine Intelligence 7, 374 (2025).
\bibitem{janzing2005} D.~Janzing, P.~Wocjan, and T.~Beth, ``non-identity-check'' is QMA-complete,
  Int. J. Quantum Inf. 3, 463 (2005).
\bibitem{fiat1987} A.~Fiat and A.~Shamir, How to prove yourself, CRYPTO '86 (1987).
\bibitem{kliuchnikov2023} V.~Kliuchnikov et al., Shorter quantum circuits via single-qubit gate
  approximation, Quantum 7, 1208 (2023).
\bibitem{kirkpatrick1983} S.~Kirkpatrick, C.~D. Gelatt, and M.~P. Vecchi, Optimization by
  simulated annealing, Science 220, 671 (1983).
\bibitem{cerny1985} V.~\v{C}ern\'y, Thermodynamical approach to the traveling salesman problem:
  an efficient simulation algorithm, J. Optim. Theory Appl. 45, 41 (1985).
\bibitem{rechemberg1973} I.~Rechenberg, Evolutionsstrategie, Frommann-Holzboog (1973).
\bibitem{hansen2001} N.~Hansen and A.~Ostermeier, Completely derandomized self-adaptation in
  evolution strategies, Evol. Comput. 9, 159 (2001).
\bibitem{glover1986} F.~Glover, Comput. Oper. Res. 13, 533 (1986).
\bibitem{glover1989} F.~Glover, Tabu search --- part I, ORSA J. Comput. 1, 190 (1989).
\bibitem{holland1975} J.~H. Holland, Adaptation in Natural and Artificial Systems, University of
  Michigan Press (1975).
\bibitem{goldberg1989} D.~E. Goldberg, Genetic Algorithms in Search, Optimization and Machine
  Learning, Addison-Wesley (1989).
\end{thebibliography}
\end{document}